\documentclass[11pt]{article}
\usepackage[preprint]{acl}
\usepackage{orcidlink}
\usepackage{times}
\usepackage[T1]{fontenc}
\usepackage{CJKutf8}
\makeatletter
\ifdefined\pdfgentounicode
  \ifnum\pdfgentounicode>0 \let\CJK@addcmap\@gobble\fi
\fi
\makeatother
\usepackage{xcolor,colortbl}
\usepackage{stfloats}
\usepackage{microtype,graphicx,amsmath,amssymb,booktabs}
\newcommand{\han}[1]{\begin{CJK*}{UTF8}{gbsn}#1\end{CJK*}}
\newcommand{\zhi}{\han{之}}
\title{\textbf{AGyS}: A Two-Stage Method for Ancient Glyph Instance Search}
\author{Haiwen Xie \textsuperscript{1,2 \orcidlink{0000-0002-8379-4736} }
   \quad
  Lan Lin\textsuperscript{3} \\
  \textsuperscript{1}School of Computer Science, Minnan Normal University, Zhangzhou, Fujian, China \\
  \textsuperscript{2}Key Laboratory of Data Science and Intelligence Application,\\ Fujian Province University, China \\
  \textsuperscript{3}School of Liberal Arts, Minnan Normal University, Zhangzhou, Fujian, China \\
  \texttt{haiwen\_xie@mnnu.edu.cn}
}
\hypersetup{pdftitle={AGyS: A Two-Stage Method for Ancient Glyph Instance Search},pdfauthor={Haiwen Xie and Lan Lin}}
\begin{document}
\maketitle
\begin{abstract}
To assess another scholar's proposed interpretation of a character on a bamboo or wooden slip (\emph{jiandu}), readers need to examine the cited glyph in context. Given only a crop from an article, how can readers quickly find the source scan in a large digital archive and locate the glyph on it? We call this task \emph{glyph instance search}.
Our method, \emph{Ancient Glyph Search} (\textbf{AGyS}), keeps low-confidence detections when indexing scans to avoid losing the source. Using crops from multiple detectors, we train a Transformer encoder to match different views of one instance and distinguish it from other instances of the same character. AGyS ranks candidates by cosine similarity between query and candidate embeddings.
On DeepJiandu, AGyS achieves a Top-1 hit rate of 98.06\% and a Top-5 hit rate of 98.88\%.
To make this search method widely available to paleographers, we developed \emph{Jiandu Reader}, a desktop application based on AGyS. We plan to distribute it free of charge to the academic community. For the AGyS code, see \url{https://github.com/H-xie/AGyS}.
\end{abstract}

\begin{figure*}[!t]
\centering
\includegraphics[width=\textwidth]{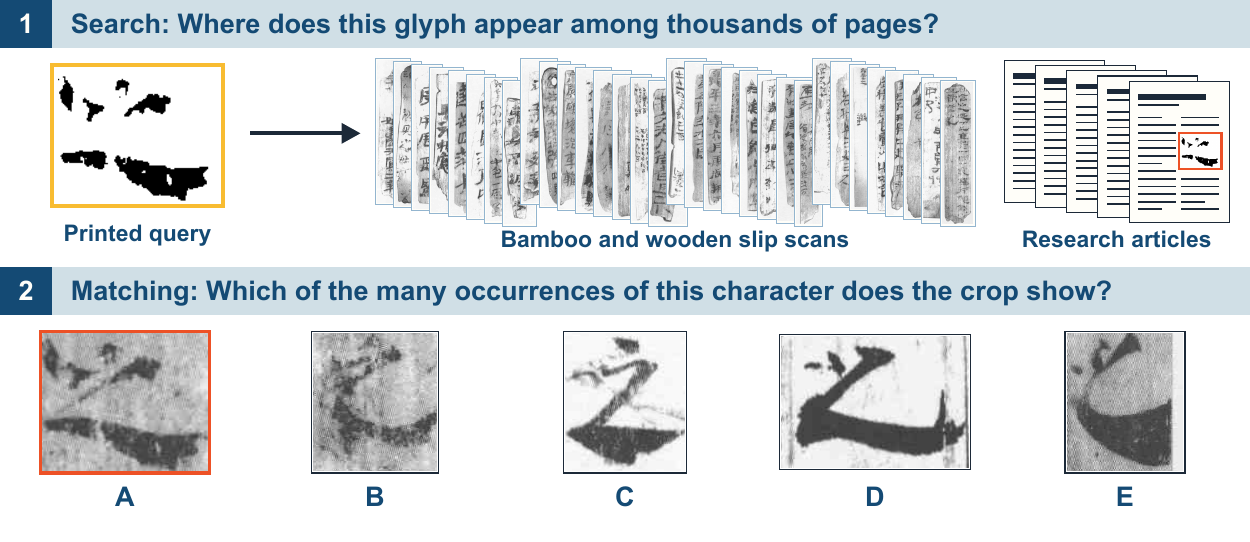}
\caption{Two challenges in glyph instance search. The character \zhi{} (\emph{zhi}) occurs many times in the collection. Of the five instances shown (A--E), only A is the source of the printed query. The scans and glyph crops shown throughout this paper are adapted from DeepJiandu \citep{liu2025deepjiandu} (CC~BY~4.0).}
\label{fig:slip}
\end{figure*}

\section{Introduction}
\label{sec:intro}

Suppose an article on ancient Chinese bamboo and wooden slips (\emph{jiandu}) illustrates a proposed \emph{liding} (\han{隶定}) with a cropped glyph, such as the printed query in Figure~\ref{fig:slip}. In Chinese paleography, \emph{liding} refers to the transcription of an ancient character into a later script. To assess the proposed \emph{liding} in context, a scholar needs to locate the glyph on the original slip. Even a cited slip number may be difficult to use if editions differ in their indexing strategy. Scholars can use the character obtained through \emph{liding} as a text query. However, text search becomes difficult when the \emph{liding} is uncertain or disputed, or when the resulting character has no Unicode code point. In such cases, scholars can use the crop itself as the query.

Here we study how to trace a cited glyph back to the original slip. Given a crop and a collection of documents containing its source, can we locate the exact instance without knowing the slip number or the character's \emph{liding}?
Authors may resize or sharpen the crop or adjust its colors before publication.

Figure~\ref{fig:slip} illustrates two challenges. The first is the scale of the \emph{search}. Given only a crop, how can we find the source page among thousands of pages and locate the glyph on it? The second challenge is \emph{matching}. The same character may occur many times, and we need to identify the exact occurrence from which the crop was taken. For example, A--E are five instances of \zhi{} (\emph{zhi}), but only A matches the query.

We propose \emph{Ancient Glyph Search} (\textbf{AGyS}), a two-stage method for glyph instance search. AGyS first detects and indexes glyphs across the collection, then ranks them by visual similarity to the query.

In summary, our contributions are as follows:
\begin{itemize}
\item We formulate glyph instance search as the task of identifying the source document and the exact location of a cited glyph from a crop alone.

\item We keep low-confidence detections in the index to reduce the risk of missing the target glyph. To train the encoder, we use crops from multiple detectors as different views of the same instance. Contrastive learning helps the encoder distinguish occurrences of the same character despite differences in crop boundaries and image processing.

\item We evaluate AGyS on DeepJiandu \citep{liu2025deepjiandu} using 89,325 simulated queries covering nine crop and image transformation settings. AGyS achieves a Top-1 hit rate of 98.06\% and a Top-5 hit rate of 98.88\%. With a precomputed index of 197,920 candidate glyphs, the average query time is 1.635\,ms on a single GPU.

\item We developed \emph{Jiandu Reader}, a desktop research tool that integrates AGyS. Scholars can drag a cropped glyph from an article into the reader and open the source scan at the matched location. Newcomers to Chinese paleography can examine the glyph in context without knowing its \emph{liding} or writing code.
\end{itemize}

\section{Related Work}
\label{sec:related}

Glyph detection provides the candidate locations for searching jiandu scans. DeepJiandu contains 7,416 infrared scans and provides a benchmark for handwritten glyph detection \citep{liu2025deepjiandu}. Earlier approaches exploit the layout of the slips. \citet{cao2022segmentation} straighten each slip and use horizontal projections to find gaps between characters. For the Liye Qin slips, the method reviewed by \citet{fu2025liye} extracts maximally stable extremal regions and applies non-maximum suppression. \citet{chen2025chu} use a detector to locate glyphs on Chu slips before identifying their components. Segmentation methods must also account for disconnected strokes and touching glyphs \citep{zhou2025wuwei,hong2026mask}. Recent detectors use deformable convolutions and spatial attention for irregular shapes, higher-resolution detection heads for small glyphs, and bidirectional feature pyramids to preserve fine strokes \citep{zhang2025feature,zhang2026ddsf,gao2026a}. More generally, Faster R-CNN classifies and refines region proposals, whereas YOLO predicts boxes directly. Feature pyramids support detection at multiple scales in both families \citep{ren2015faster,redmon2016yolo,lin2017feature}.

The definition of a match depends on the retrieval task. Unicode assigns code points to abstract characters \citep{unicode2025}. Glyce and ChineseBERT use glyph appearance to enrich character representations \citep{meng2019glyce,sun2021chinesebert}. For ancient scripts, ZiNet uses shared components to find related characters \citep{chi2022zinet}, and \citet{yang2026diachronic} retrieve later forms of a character from earlier ones. A source search requires an instance-level representation because two glyphs with the same \emph{liding} can occur at different locations, including on the same slip. Instance discrimination and supervised contrastive learning offer ways to define which images should share a representation \citep{wu2018instance,khosla2020supervised}. In our task, multiple crops of the same written occurrence share an instance label.

Image-based word spotting can retrieve multiple occurrences of a word from a query image. Ctrl-F-Net combines detection and retrieval and was evaluated on English handwriting and Swedish court records \citep{almazan2014word,wilkinson2017neural}. Historical pattern spotting likewise searches for recurring visual motifs across scales, and work on Chinese manuscripts compares the shapes of individual glyphs \citep{ubeda2020spotting,xu2025search}. In glyph instance search, the reader needs the position of the particular occurrence reproduced in the query.

Local image matching and document patch retrieval address complementary parts of this problem. HPatches evaluates matching against pre-extracted image patches with corresponding regions and distractors \citep{balntas2017hpatches}. HOTPAPER recovers the source document, page, and position of a photographed passage using the relative layout of word boxes \citep{erol2008hotpaper}. A crop of a single glyph offers little of that layout. Image copy detection can trace an edited image to its source, while distinguishing repeated glyphs on that source still requires within-page localization \citep{pizzi2022copy}.

\begin{figure*}[!t]
\centering
\includegraphics[width=\textwidth]{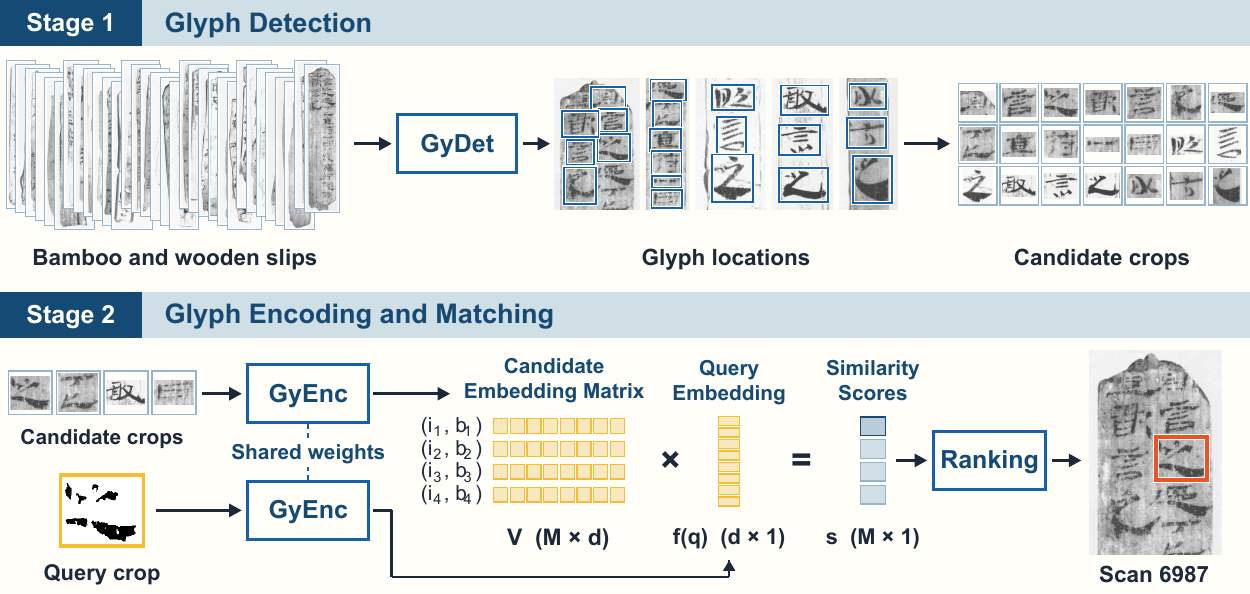}
\caption{The two stages of AGyS. In Stage~1, GyDet locates candidate glyphs in the scans. In Stage~2, GyEnc encodes the candidate crops and the query with shared weights. With $L_2$-normalized embeddings, the matrix--vector product $\mathbf{s}=Vf(q)$ gives the cosine similarities used for ranking. Row $j$ of $V$ corresponds to location $(i_j,b_j)$. The red box marks the source of the query in Figure~\ref{fig:slip}. }
\label{fig:agys-overview}
\end{figure*}

\section{Ancient Glyph Search (\textbf{AGyS})}
\label{sec:method}
\subsection{Formulation}
\label{sec:formulation}

Each time a scribe writes a character, the result is a distinct \emph{glyph instance} $g$. Given a collection of scans $\mathcal I=\{I_i\}_{i=1}^N$, the reader supplies only a crop $q$ of an instance $g_q$ in $\mathcal I$. The crop is made by hand, independently of the detector, and may have been edited.

Each triple $(g,i,b^\star)$ in the annotation set $\mathcal G$ records an instance $g$, a scan index $i$ and the bounding box $b^\star$ of $g$ in $I_i$. The source locations of $q$ form the set
\begin{equation}
  \mathcal L(q)=\{(i,b^\star)\mid(g_q,i,b^\star)\in\mathcal G\}\ne\varnothing.
\end{equation}

Let $\mathcal C$ be the set of candidate locations $(i,b)$, where $b$ is a predicted box in $I_i$. The task is to rank candidates by decreasing score $s(q,i,b)$ so that a match to any source in $\mathcal L(q)$ appears as early as possible.

\subsection{Glyph Detection (\textbf{GyDet})}
\label{sec:agys}

AGyS first locates glyphs in the scans and then matches them to $q$ (Figure~\ref{fig:agys-overview}). Applying GyDet to each scan gives the candidate set
\begin{equation}
  \mathcal C=\{(i,b)\mid 1\le i\le N,\ b\in\operatorname{GyDet}(I_i)\}.
\end{equation}

\begin{figure*}[!t]
\centering
\includegraphics[width=\textwidth]{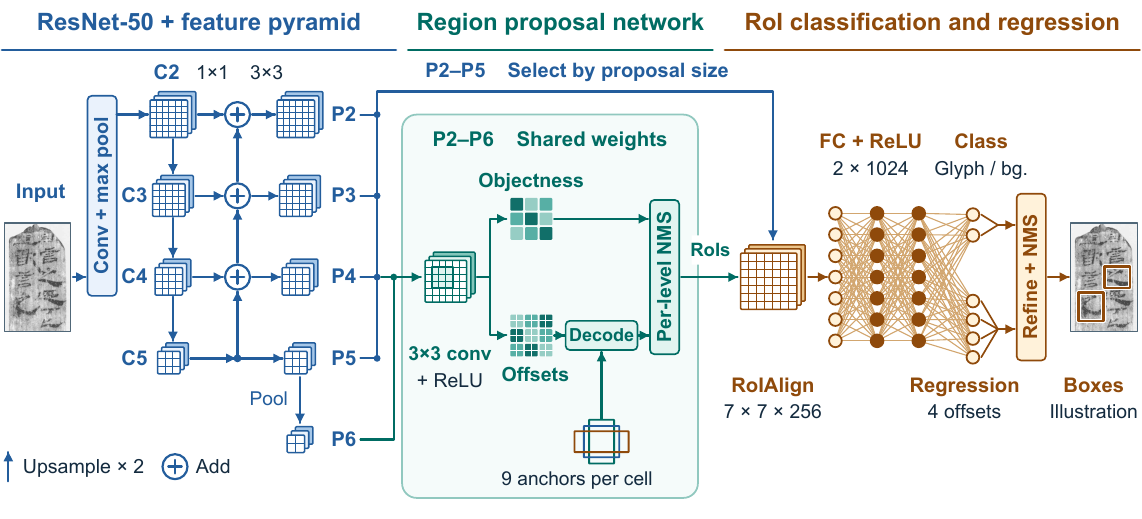}
\caption{Architecture of GyDet. A ResNet-50 backbone and a feature pyramid network extract multiscale features from each scan. GyDet uses these features to propose candidate regions, classify each region as glyph or background, and refine the bounding boxes for subsequent glyph matching.}
\label{fig:agys-detector}
\end{figure*}

Based on Faster R-CNN \citep{ren2015faster}, we designed \textbf{GyDet} (Glyph Detector), a model for locating individual glyphs on bamboo and wooden slips (Figure~\ref{fig:agys-detector}). We adopted ResNet-50 as the backbone and incorporated a Feature Pyramid Network (FPN) \citep{lin2017feature} to detect glyphs at different scales. The FPN combines high-resolution features from shallower layers with upsampled features from deeper layers through lateral connections.

The region proposal network places anchors on a grid at each level. The spacing between anchor centers equals the stride in input pixels, doubling at each level from P2 to P6.

Resizing a narrow slip can leave a glyph only a few pixels wide. Within the grid, the horizontal distance to the nearest anchor center is at most half a stride. Keeping P2 halves this bound relative to P3 before box regression.

The network scores and adjusts anchors, then applies non-maximum suppression (NMS) per level. RoIAlign interpolates features at fractional coordinates. The region of interest (RoI) head classifies each proposal as glyph or background and refines its coordinates. A final NMS step removes redundant boxes.

\subsection{Matching with Glyph Encoder (\textbf{GyEnc})}
\label{sec:gyenc}

The glyph encoder (\textbf{GyEnc}) maps each crop $x$ to an $L_2$-normalized vector $f(x)$. For each candidate crop $x_{i,b}=\operatorname{crop}(I_i,b)$, the match score is the cosine similarity
\begin{equation}
  s(q,i,b)=f(q)^\top f(x_{i,b}).
  \label{eq:instance-score}
\end{equation}

For a random query $q$, let $C$ be the event that at least one candidate in $\mathcal C$ locates $g_q$ at a source in $\mathcal L(q)$. Let $S$ be the event that such a candidate ranks first. Since $S$ implies $C$, for $\Pr(C)>0$ we have
\begin{equation}
  \Pr(S)=\Pr(C)\,\Pr(S\mid C).
  \label{eq:search-success}
\end{equation}

Keeping more boxes can increase $\Pr(C)$, but visually similar candidates can reduce $\Pr(S\mid C)$.

\begin{figure*}[!t]
\centering
\includegraphics[width=\textwidth]{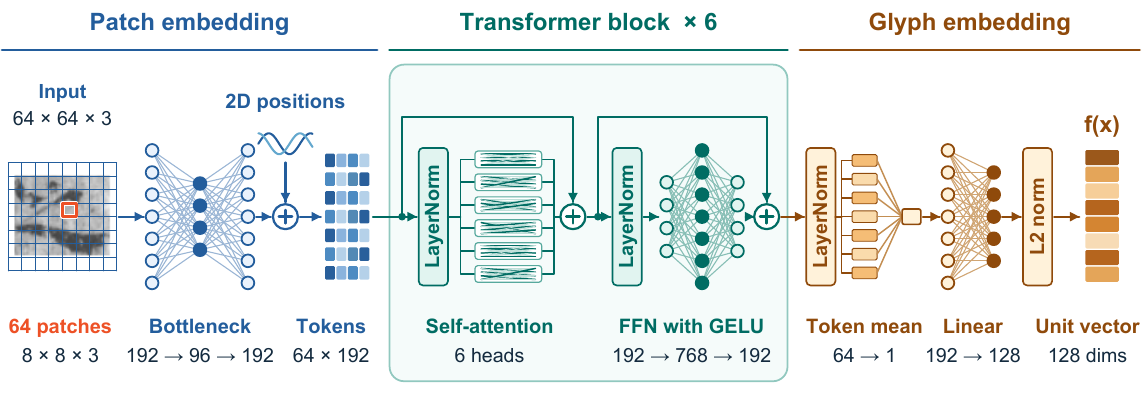}
\caption{Architecture of GyEnc. The encoder divides each glyph crop into 64 patches and adds positional encodings to the patch embeddings. Six Transformer blocks process the resulting tokens. The encoder averages the output tokens, projects the mean to 128 dimensions, and applies $L_2$ normalization to obtain the glyph embedding.}
\label{fig:agys-encoder}
\end{figure*}

GyEnc processes both $q$ and $x_{i,b}$ in the same way. It resizes each RGB crop $x$ proportionally and centers it on a white square (Figure~\ref{fig:agys-encoder}). We use color augmentation during training to accommodate visible-light scans. We flatten $n$ disjoint $p\times p$ patches into vectors $x_k\in\mathbb R^D$, where $D=3p^2$.

Inspired by Just image Transformers (JiT) \citep{li2025basics}, we project each patch to $h<D$ dimensions and back to $D$. For each patch $k$, we apply sine and cosine functions at 48 fixed frequencies to its horizontal and vertical coordinates separately. We concatenate the four resulting vectors to obtain the 192-dimensional positional encoding $\pi_k$. With weights $W_i$ and biases $b_i$, the resulting token is
\begin{equation}
  t_k=W_2(W_1x_k+b_1)+b_2+\pi_k.
\end{equation}

The bottleneck keeps all $n$ patch positions. The linear part $P=W_2W_1$ has rank at most $h$, so $\dim\ker P\ge D-h$. If each patch changes by $\delta_k$ with $P\delta_k=0$, all tokens and matching scores remain unchanged.

Vertical compression can move strokes across patch boundaries. The rank bound does not guarantee invariance to this change. We train on differently cropped and rescaled views of each instance (Section~\ref{sec:agys-training}).

In each self-attention layer, a patch can attend to all other patches in the glyph image. The inner product $\pi_u^\top\pi_v$ of two positional encodings depends only on the relative displacement of the patches.

We apply layer normalization to each output token of the pre-norm Transformer, average the tokens, project to $d$ dimensions, and $L_2$-normalize to obtain $f(x)$.

For matching, we keep all valid bounding boxes returned by GyDet after NMS without applying an additional confidence threshold. We compare the GyEnc embedding $f(q)$ with all $M=|\mathcal C|$ candidate embeddings. For candidate $(i_j,b_j)$, row $j$ of $V\in\mathbb R^{M\times d}$ is $f(x_{i_j,b_j})^\top$. Stacking the scores from Eq.~\eqref{eq:instance-score} gives
\begin{equation}
  \mathbf s=Vf(q),\qquad s_j=s(q,i_j,b_j).
\end{equation}

We return $(i_j,b_j,s_j)$ in descending order of $s_j$, breaking ties by scan index and box order. We use $\mathcal L(q)$ only for evaluation (Eq.~\eqref{eq:retrieval-hit}).

\subsection{Training the Detector and Encoder}
\label{sec:agys-training}

We train GyDet and GyEnc separately.

Each training image for GyDet combines several slips from the DeepJiandu training set. The intersection over union (IoU) with the annotated boxes determines the labels of anchors and proposals. For each annotated box, the anchor with the highest IoU also qualifies as a positive if its IoU exceeds a minimum threshold. The region head samples both proposals and annotated boxes.

The detection loss combines classification and bounding box regression at both stages of GyDet and is defined as
\begin{equation}
  \mathcal L_{\mathrm{det}}=
  \sum_t\frac{\sum_{u\in S_t}c_t(u)+\sum_{u\in S_t^+}r_t(u)}{|S_t|},
\end{equation}
where $t$ indexes the region proposal network and the region head, $S_t$ is the set of boxes sampled at stage $t$, and $S_t^+$ is its positive subset. For a box $u$, the classification loss $c_t(u)$ is the binary cross-entropy for objectness in the proposal network and the softmax cross-entropy for glyph versus background in the region head. For a positive box, $r_t(u)$ is the sum of the smooth $L_1$ losses over the coordinate offsets.

GyDet is trained by stochastic gradient descent (SGD), with ResNet-50 frozen through C2 and the backbone's batch normalization statistics fixed.

GyEnc uses supervised contrastive learning \citep{khosla2020supervised} with one label per glyph instance. For each training annotation $(g,i,b^\star)\in\mathcal G$, the crop $\operatorname{crop}(I_i,b^\star)$ serves as the reference for $g$. Table~\ref{tab:queries} illustrates how we vary crop boundaries and image appearance. In each epoch, we generate one query per instance by sampling uniformly from the two margin settings and the five individual image transformations.
To account for variations in crop boundaries, we group each reference crop with matching crops from multiple detectors (Section~\ref{sec:search-results}). For each distinct detector crop, both the original and a copy with the combined transformations shown in Table~\ref{tab:queries} serve as anchors for the same glyph instance. 

\begin{table*}[!t]
\centering
\caption{Nine query variants of the same glyph \han{中} (\emph{zhong}) from test scan 495. The first three crops use the annotated box with no added margin, a fixed margin of 10\% per side, and random margins of 5--30\% per side, respectively. The other six variants use the fixed-margin crop.}
\label{tab:queries}
\footnotesize\setlength{\tabcolsep}{0pt}
\begin{tabular*}{\textwidth}{@{\extracolsep{\fill}}*{9}{c}@{}}
\toprule
\textbf{\shortstack{No\\margin}} & \textbf{\shortstack{Fixed\\margin}} & \textbf{\shortstack{Random\\margins}} &
\textbf{\shortstack{Uniform\\scale}} & \textbf{\shortstack{Nonuniform\\scale}} & \textbf{\shortstack{Background\\color}} &
\textbf{Blur} & \textbf{Sharpening} & \textbf{Combined} \\
\midrule
\includegraphics[width=40pt]{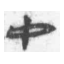} &
\includegraphics[width=40pt]{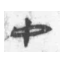} &
\includegraphics[width=40pt]{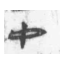} &
\includegraphics[width=40pt]{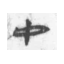} &
\includegraphics[width=40pt]{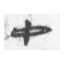} &
\includegraphics[width=40pt]{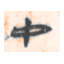} &
\includegraphics[width=40pt]{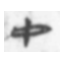} &
\includegraphics[width=40pt]{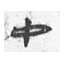} &
\includegraphics[width=40pt]{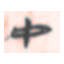} \\
\bottomrule
\end{tabular*}
\end{table*}

The contrastive loss assigns greater weight to the negatives most similar to the anchor. For an anchor $a$, the loss is
\begin{equation}
  \ell_a=\log\!\sum_{j\in P_a\cup N_a}w_{aj}e^{z_{aj}}
  -\frac{1}{|P_a|}\sum_{p\in P_a}z_{ap},
\end{equation}
where $P_a$ contains all other views of the same glyph instance, including the reference, and $N_a$ contains all views of other instances in the batch, even those of the same character. For a view $j$, $z_{aj}=f(a)^\top f(j)/\tau$ is the cosine similarity scaled by the temperature $\tau$. The weight $w_{aj}$ is $\lambda>1$ for the $\lceil\rho|N_a|\rceil$ most similar negatives and $1$ otherwise, where $\rho$ denotes the fraction of negatives to upweight. AdamW minimizes the encoder loss
\begin{equation}
  \mathcal L_{\mathrm{enc}}=
  \frac{1}{|\mathcal B|}\sum_{g\in\mathcal B}
  \frac{1}{|A_g|}\sum_{a\in A_g}\ell_a,
\end{equation}
where $\mathcal B$ is the set of glyph instances in the batch, $A_g$ contains all views of instance $g$ except its reference, and $\ell_a$ is the loss for anchor $a\in A_g$. Averaging first over anchors and then over instances gives each instance equal weight regardless of the number of views.

\subsection{Evaluation Metrics}
\label{sec:metrics}

We report Top-1, Top-5, and mean reciprocal rank (MRR) using the first hit rank $R(q)$ for each query $q$. For a box $b=(x_1,y_1,x_2,y_2)$, the unrounded center coordinates are
\begin{equation}
  c_x(b)=\frac{x_1+x_2}{2},\qquad
  c_y(b)=\frac{y_1+y_2}{2},
\end{equation}
where $(x_1,y_1)$ and $(x_2,y_2)$ are the upper left and lower right corners in scan coordinates.

A candidate $(\hat i_k,\hat b_k)$ at rank $k$ is a hit if its box and a source box $b^\star$ on the same scan each contain the other's center. For at least one $(\hat i_k,b^\star)\in\mathcal L(q)$, the following four inequalities must hold simultaneously.
\begin{equation}
\label{eq:retrieval-hit}
  \begin{aligned}
    x_1^\star &\le c_x(\hat b_k) < x_2^\star,\\
    y_1^\star &\le c_y(\hat b_k) < y_2^\star,\\
    \hat x_{k,1} &\le c_x(b^\star) < \hat x_{k,2},\\
    \hat y_{k,1} &\le c_y(b^\star) < \hat y_{k,2},
  \end{aligned}
\end{equation}
where hats denote candidate coordinates and stars denote source coordinates. We check overlapping boxes independently.

Several candidates may match the same glyph instance. We define the first hit rank as
\begin{equation}
\label{eq:first-hit-rank}
  R(q)=
  \begin{cases}
    \min \mathcal H(q), & \mathcal H(q)\ne\varnothing,\\
    +\infty, & \mathcal H(q)=\varnothing,
  \end{cases}
\end{equation}
where $\mathcal H(q)$ is the set of ranks $k\in\{1,\ldots,M\}$ at which a candidate satisfies Eq.~\eqref{eq:retrieval-hit} for query $q$. For example, if the only hits occur at ranks 3 and 5, then $R(q)=3$. A query with no hit contributes zero to Top-1, Top-5, and MRR.

Coverage is the fraction of queries with at least one hit. Conditional Top-1 is the fraction of those queries with a hit at rank one. Together, these measures separate candidate coverage from ranking performance (Eq.~\eqref{eq:search-success}).

\section{Experiments}
\label{sec:experiments}

\subsection{Dataset}
\label{sec:dataset}

We use DeepJiandu \citep{liu2025deepjiandu}, our sole manuscript dataset. It provides 7,416 infrared scans of bamboo and wooden slips with 99,852 bounding boxes across 2,242 character classes. We follow the released split by scan. We exclude training scan 1302 and its 24 boxes because the image is 375 pixels wide but the annotation specifies 347. This leaves 5,921 training scans with 79,473 boxes. The validation and test sets contain 751 scans with 10,428 boxes and 743 scans with 9,927 boxes, respectively. Crops inherit their source split. We group them by annotated instance, keeping different instances of the same character distinct.

We crop queries from annotations independently of GyDet. Two identical boxes on scan 5611 count only for detection. Of the 9,925 remaining test annotations, two on scan 5633 mark one glyph. We accept either box for queries from either annotation.

Training queries are resampled each epoch. The nine variants in Table~\ref{tab:queries} yield 93,852 validation queries and 89,325 test queries, nine per eligible annotation. We round margins outward to whole pixels and clip crops to the scan. For fixed-margin crops, clipping reduces at least one margin below 10\% for 426 of 9,925 test crops.

For random-margin crops, we sample each margin independently. Scaling by $s\in[0.85,1.12]$ can leave pixel dimensions unchanged after rounding. The test queries contain 87,705 distinct images. We score all queries equally.

\subsection{Training Setup}
\label{sec:setup}

For GyDet, we used the JianduMix mosaic construction method of \citet{zhang2026ddsf}. Using 5,862 training scans, we generated 4,000 grayscale mosaics of $1024\times1024$ pixels, each containing 5-8 slips, with 353,050 annotated boxes in total.

We initialize GyDet's ResNet-50 backbone with ImageNet weights and use horizontal flips ($p=0.5$, Table~\ref{tab:gydet-settings}). We select the checkpoint with the highest average precision (AP) on 751 validation scans, matching boxes one-to-one within a quarter of the annotated diagonal.

\begin{table}[!ht]
\centering
\small\renewcommand{\arraystretch}{0.96}\setlength{\tabcolsep}{2pt}
\caption{Training settings for GyDet.}
\label{tab:gydet-settings}
\begin{tabular*}{\linewidth}{@{\extracolsep{\fill}}lr@{}}
\toprule
\textbf{Training parameter} & \textbf{Value} \\
\midrule
Input (pixels) & $1024\times1024$ \\
Batch size & 2 images \\
Optimizer & SGD \\
Momentum & 0.9 \\
Peak learning rate & $5\times10^{-3}$ \\
Linear warmup & 500 steps \\
Learning rate decay & $\times0.1$ at epochs 9 and 12 \\
Weight decay & $10^{-4}$ \\
Precision & Mixed BF16 \\
Epochs trained / selected epoch & 32 / 12 \\
\bottomrule
\end{tabular*}
\end{table}

For GyEnc, each of the 79,473 training annotations provides a reference crop and a query. We supplement these pairs with detector crops as described in Section~\ref{sec:agys-training}. We compute base dimensions that preserve the aspect ratio with a 56-pixel longer side (Table~\ref{tab:gyenc-settings}). After applying any scale factors to these dimensions, we resize the original crop once using bilinear interpolation. We pool predictions for 10,428 fixed-margin validation queries against a fixed set of 43,667 candidate boxes and select the checkpoint with the highest mean AP (mAP) over IoU thresholds $0.50,0.55,\ldots,0.95$. Ties favor earlier epochs.

\begin{table}[!ht]
\centering
\small\renewcommand{\arraystretch}{0.96}\setlength{\tabcolsep}{2pt}
\caption{Training settings for GyEnc.}
\label{tab:gyenc-settings}
\begin{tabular*}{\linewidth}{@{\extracolsep{\fill}}lr@{}}
\toprule
\textbf{Training parameter} & \textbf{Value} \\
\midrule
Input (pixels) & $64\times64$ \\
Batch size & 32 glyph instances \\
Optimizer & AdamW \\
Peak learning rate & $3\times10^{-4}$ \\
Linear warmup & 3 epochs \\
Learning rate decay & Cosine to zero \\
Weight decay & $10^{-2}$ \\
Precision & FP32 \\
Temperature $\tau$ & 0.07 \\
Hard negative fraction $\rho$ & 0.25 \\
Hard negative weight $\lambda$ & 2 \\
Epochs trained / selected epoch & 30 / 29 \\
\bottomrule
\end{tabular*}
\end{table}

\newcommand{\firsthitrows}{%
YOLO26n & 28,261 & encoder-CNN & 86.12 & 5.56 & 7.11 & 1.21 & 91.68 & 0.8866 & 98.79 \\
 &  & encoder-ViT & 95.11 & 1.99 & 1.68 & 1.21 & 97.11 & 0.9603 & 98.79 \\
 &  & GyEnc & 96.59 & 1.07 & 1.13 & 1.21 & 97.66 & 0.9708 & 98.79 \\
\rowcolor{SlipGroup}YOLO26n-P2 & 40,938 & encoder-CNN & 86.73 & 5.39 & 7.38 & 0.49 & 92.12 & 0.8922 & 99.51 \\
\rowcolor{SlipGroup} &  & encoder-ViT & 96.12 & 1.85 & 1.54 & 0.49 & 97.96 & 0.9696 & 99.51 \\
\rowcolor{SlipGroup} &  & GyEnc & 97.63 & 0.89 & 0.99 & 0.49 & 98.52 & 0.9803 & 99.51 \\
YOLO26n-P2+DFF & 49,170 & encoder-CNN & 86.51 & 5.63 & 7.52 & 0.33 & 92.14 & 0.8913 & 99.67 \\
 &  & encoder-ViT & 96.59 & 1.69 & 1.38 & 0.33 & 98.29 & 0.9736 & 99.67 \\
 &  & GyEnc & 97.78 & 0.99 & 0.90 & 0.33 & 98.77 & 0.9823 & 99.67 \\
\rowcolor{SlipGroup}DDSF-YOLO & 40,248 & encoder-CNN & 88.22 & 4.93 & 6.36 & 0.49 & 93.14 & 0.9051 & 99.51 \\
\rowcolor{SlipGroup} &  & encoder-ViT & 96.54 & 1.75 & 1.21 & 0.49 & 98.29 & 0.9734 & 99.51 \\
\rowcolor{SlipGroup} &  & GyEnc & 97.85 & 0.86 & 0.80 & 0.49 & 98.71 & 0.9824 & 99.51 \\
GyDet & 197,920 & encoder-CNN & 87.01 & 5.38 & 7.30 & 0.31 & 92.39 & 0.8951 & \textbf{99.69} \\
 &  & encoder-ViT & 96.50 & 1.84 & 1.35 & 0.31 & 98.34 & 0.9733 & \textbf{99.69} \\
\rowcolor{SlipResult} &  & GyEnc & \textbf{98.06} & 0.83 & 0.80 & 0.31 & \textbf{98.88} & \textbf{0.9843} & \textbf{99.69} \\
}

\subsection{Glyph Search Results}
\label{sec:search-results}

GyDet applies NMS at IoU thresholds of 0.70 for proposals and 0.50 for detections. We index all 197,920 valid boxes from the 743 scans, up to 900 per scan. We report results for all 89,325 test queries and separately for the 9,925 queries of each transformation.

AGyS achieves 98.06\% Top-1, 98.88\% Top-5 and 0.9843 MRR (Table~\ref{tab:pairings}).

\begin{table*}[!t]
\centering
\small\renewcommand{\arraystretch}{1.20}\setlength{\tabcolsep}{4.35pt}
\setlength{\aboverulesep}{0pt}\setlength{\belowrulesep}{0pt}
\definecolor{SlipGroup}{HTML}{D0DFE6}
\definecolor{SlipResult}{HTML}{F8E8C1}
\definecolor{SlipRule}{HTML}{144A74}
\arrayrulecolor{SlipRule}
\caption{Distribution of first hit ranks $R(q)$ (Eq.~\eqref{eq:first-hit-rank}) over all queries. Each rank group shows the percentage of queries in that group. Coverage is the percentage of queries with $R(q)<+\infty$. Each detector supplies $M$ boxes across 743 test scans. Encoders in the same group rank the same boxes. Bold marks the best reported \mbox{Top-1}, \mbox{Top-5}, MRR, and coverage.}
\label{tab:pairings}
\begin{tabular}{lrlrrrrrrr}
\toprule
 & & & \multicolumn{4}{c}{\textbf{\boldmath First hit rank $R(q)$ (\%)}} & & & \\
\cmidrule(lr){4-7}
\textbf{Detector} & \textbf{\boldmath Boxes $M$} & \textbf{Encoder} & \textbf{1 (\mbox{Top-1})} & \textbf{2--5} & \textbf{\boldmath 6--$M$} & \textbf{\boldmath $+\infty$} & \textbf{\mbox{Top-5} (\%)} & \textbf{MRR} & \textbf{Coverage (\%)} \\
\midrule
\firsthitrows
\bottomrule
\end{tabular}
\arrayrulecolor{black}
\end{table*}
GyDet covers 99.69\% of queries. Among these, 98.36\% have a hit at rank one. Multiplying the unrounded rates gives 98.06\% Top-1 (Eq.~\eqref{eq:search-success}). Of the queries that miss at rank one, 83.92\% have a hit farther down the list. The remaining 16.08\% have no qualifying box.

For a separate test query obtained by vertically compressing the crop of \zhi{} at A in Figure~\ref{fig:slip}, the cosine distance to the original crop of A is 0.0059 and to B is 0.7845. In the full index, the first four boxes all locate A. None of the first five locates B.

We evaluated the same rankings under two alternative hit criteria. Requiring the distance between box centers to be less than half the diagonal of the annotated box yielded 98.23\% Top-1, although this rule can accept boxes that do not overlap the target.

We also added a uniqueness constraint to Eq.~\eqref{eq:retrieval-hit}. A predicted box must contain no other glyph center, and its center must lie outside all other annotations. This reduced Top-1 from 98.06\% to 95.32\%. Of the 2,447 first-place hits rejected by this constraint, 2,418 matched only the intended instance under mutual center containment. Just 29 of the original 87,590 first-place hits matched multiple instances.

\paragraph{Comparison with other detectors and encoders.}
To compare encoders on the same candidate boxes, we pair GyEnc, \mbox{encoder-CNN}, and \mbox{encoder-ViT} with each of five detectors (Table~\ref{tab:pairings}): YOLO26n, YOLO26n-P2, YOLO26n-P2 with detail feature fusion (DFF), grayscale DDSF-YOLO, and GyDet. Grayscale DDSF-YOLO also supplies the 43,667 validation boxes used to select the GyEnc checkpoint.

The first four detectors supply the additional crops for training GyEnc. For each detector, we match detections to annotations one-to-one within each training scan at $\mathrm{IoU}\ge 0.50$. After deduplication within each instance, the 311,039 detector crops and their 311,039 augmented copies bring the total to 781,024 training views per epoch, including 79,473 reference crops and 79,473 simulated queries. The 425 instances with no match keep their reference and query crops. No training crops come from GyDet.

All three encoders produce 128-dimensional vectors. We randomly initialized \mbox{encoder-CNN} and trained its three convolutional blocks in a separate run. For this comparison, we froze the weights from epoch 26, which achieved the highest validation mAP. In the order shown in Table~\ref{tab:pairings}, \mbox{encoder-CNN} produced 13, 13, 1, 3, and 103 zero vectors for the five detectors, respectively. We keep these candidates and assign them a score of zero because cosine similarity is undefined for zero vectors.

On all five candidate sets, GyEnc achieves the highest Top-1, Top-5 and MRR. With the same training crops and negative weights, its Top-1 exceeds that of \mbox{encoder-ViT} by 1.19--1.56 percentage points. The two models differ in depth (six versus four Transformer blocks) and parameter count as well as patch projection, so this comparison cannot isolate the effect of the bottleneck. With GyDet, GyEnc ranks the source first for 98.06\% of queries, compared with 96.50\% for \mbox{encoder-ViT} and 87.01\% for \mbox{encoder-CNN}.

Table~\ref{tab:pairings} also compares the five detectors with GyEnc held fixed. GyDet achieves the highest Top-1, Top-5, MRR, and coverage. Its Top-1 exceeds that of DDSF-YOLO by 0.21 percentage points (98.06\% vs.\ 97.85\%), with nearly five times as many indexed boxes (197,920 vs.\ 40,248). The four YOLO detectors use $640\times640$ inputs, a score floor of 0.001 and at most 300 boxes per scan. GyDet uses $1024\times1024$ inputs and keeps up to 900 boxes per scan. All five use final non-maximum suppression at IoU 0.50.

\begin{figure*}[!t]
\centering
\includegraphics[width=\textwidth]{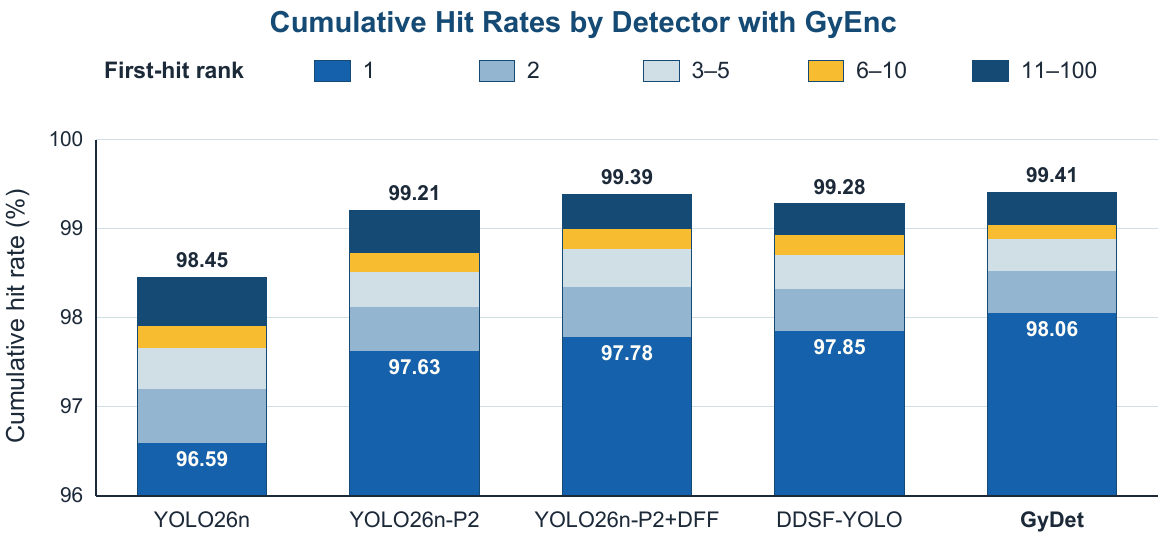}
\caption{Cumulative hit rates for five detectors paired with GyEnc. Each segment adds the share of the 89,325 queries whose first hit falls in the indicated rank range. Labels inside and above the bars show Top-1 and Top-100 (\%), respectively. The vertical axis starts at 96\%.}
\label{fig:cmc}
\end{figure*}

\begin{figure*}[!t]
\centering
\includegraphics[width=\textwidth]{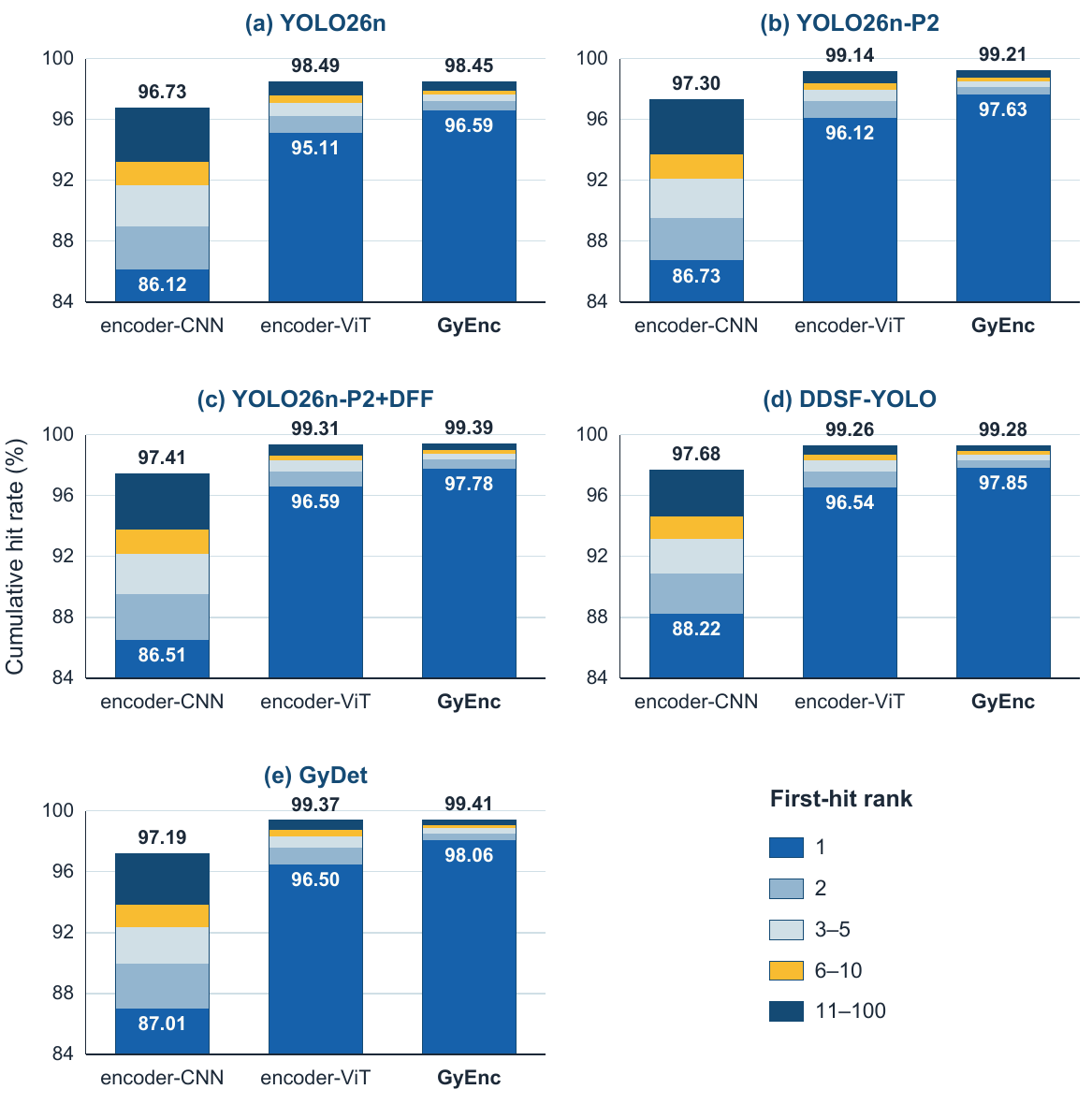}
\caption{Cumulative hit rates by encoder on the same candidate boxes within each panel. Segments group the 89,325 queries by first-hit rank. Labels inside and above the bars show Top-1 and Top-100 (\%), respectively. The vertical axis starts at 84\%.}
\label{fig:cmc-encoders}
\end{figure*}

Figures~\ref{fig:cmc} and~\ref{fig:cmc-encoders} show how often the source appears among the first $k$ results. With AGyS, the cumulative hit rate rises from 98.06\% at rank 1 to 98.88\% at rank 5, 99.04\% at rank 10, and 99.41\% at rank 100.

\subsection{Ablation Study}
\label{sec:ablation}

We examined how the detection threshold, training crops, and treatment of negative examples affect retrieval (Table~\ref{tab:ablations}). All comparisons use the same GyDet predictions and queries.

\begin{table}[!ht]
\centering\footnotesize\setlength{\tabcolsep}{1.7pt}
\caption{Ablation study of AGyS. P2+DFF denotes YOLO26n-P2+DFF. Nearby sampling selects spatially adjacent pairs and gives all negatives equal weight. All scores except MRR are percentages.}
\label{tab:ablations}
\begin{tabular*}{\linewidth}{@{\extracolsep{\fill}}lrrrr@{}}
\toprule
\textbf{Method} & \textbf{\mbox{Top-1}} & \textbf{\mbox{Top-5}} & \textbf{MRR} & \textbf{Coverage} \\
\midrule
AGyS & \textbf{98.06} & \textbf{98.88} & \textbf{0.9843} & 99.69 \\
\midrule
w/o detector crops & 90.69 & 94.14 & 0.9229 & 99.69 \\
w/o P2+DFF crops & 97.92 & 98.86 & 0.9835 & 99.69 \\
\midrule
w/o neg. weighting & 97.89 & 98.84 & 0.9832 & 99.69 \\
w/ nearby sampling & 97.81 & 98.82 & 0.9827 & 99.69 \\
\midrule
w/ conf. filtering & 90.18 & 90.71 & 0.9042 & 91.25 \\
\bottomrule
\end{tabular*}
\end{table}

Filtering at the threshold that maximizes validation $F_1$ for glyph detection at IoU 0.50 ($t\approx 0.404$) removes 95.26\% of GyDet boxes. Coverage falls from 99.69\% to 91.25\% and Top-1 from 98.06\% to 90.18\%. Among queries that lose a first-place hit, 90.40\% lose every qualifying box.

Even among queries with a hit under both policies, Top-1 falls from 99.29\% to 98.82\%. Filtering can thus remove the best match while leaving a lower-ranked box at the same location.

Keeping all GyDet boxes fixes coverage at 99.69\%. With only annotated crops and their augmentations, Top-1 is 90.69\%. Adding crops from YOLO26n, YOLO26n-P2 and grayscale DDSF-YOLO raises Top-1 to 97.92\%. Adding \mbox{YOLO26n-P2+DFF} crops brings it to 98.06\%. The 7.37 percentage point gain reflects better ranking. On the same covered queries, Top-1 rises from 90.97\% to 98.36\%.

Adding crops from all four detectors improves Top-1 across all nine query variants. The largest gain occurs when the four margins vary independently, from 87.62\% to 97.75\% (+10.14 percentage points).

With crops from all four detectors, doubling the weight of the most similar 25\% of negatives raises Top-1 from 97.89\% to 98.06\%. With equal weights, sampling nearby pairs yields 97.81\%. We sample roughly half of each batch at random. For each sampled instance, we seek the nearest unused instance on the same scan by center distance. If none remains, we draw at random.

\subsection{Sensitivity to Query Variance}
\label{sec:transformations}

Table~\ref{tab:conditions} compares nine query variants generated from the same 9,925 test annotations. To evaluate matching independently of detection, we use GyEnc to encode crops from all 9,927 test annotations and rank them by cosine similarity to the query. Each indexed crop uses the annotated box without an added margin. In this setting, only the source annotation ID counts as a hit.

\begin{table*}[!t]
\centering
\small
\caption{Sensitivity to query transformations (Table~\ref{tab:queries}). AGyS searches 197,920 detected boxes. The matching-only evaluation uses 9,927 annotated boxes. Both settings use the same 9,925 queries per variant and 89,325 queries overall.}
\label{tab:conditions}
\begin{tabular*}{\textwidth}{@{\extracolsep{\fill}}lrrrrrr@{}}
\toprule
 & \multicolumn{3}{c}{\textbf{AGyS (detected boxes)}} & \multicolumn{3}{c}{\textbf{GyEnc matching (annotated boxes)}} \\
\cmidrule(lr){2-4}\cmidrule(lr){5-7}
\textbf{Transformation} & \textbf{Top-1 (\%)} & \textbf{Top-5 (\%)} & \textbf{MRR} & \textbf{Top-1 (\%)} & \textbf{Top-5 (\%)} & \textbf{MRR} \\
\midrule
No margin & 97.92 & 98.80 & 0.9831 & 100.00 & 100.00 & 1.0000 \\
Fixed margin & 98.33 & 99.01 & 0.9863 & 99.89 & 100.00 & 0.9993 \\
Random margins & 97.75 & 98.80 & 0.9824 & 99.51 & 99.94 & 0.9969 \\
Uniform scale & 98.24 & 98.97 & 0.9856 & 99.88 & 100.00 & 0.9993 \\
Nonuniform scale & 98.20 & 98.95 & 0.9854 & 99.89 & 100.00 & 0.9994 \\
Background color & 98.34 & 98.97 & 0.9863 & 99.87 & 100.00 & 0.9992 \\
Blur & 97.69 & 98.65 & 0.9813 & 99.79 & 100.00 & 0.9987 \\
Sharpening & 98.29 & 99.01 & 0.9861 & 99.87 & 100.00 & 0.9992 \\
Combined & 97.76 & 98.77 & 0.9821 & 99.79 & 100.00 & 0.9988 \\
\midrule
All queries & 98.06 & 98.88 & 0.9843 & 99.83 & 99.99 & 0.9990 \\
\bottomrule
\end{tabular*}
\end{table*}

With no margin, each query is identical to its indexed annotation crop. The source crop ranks first for all 9,925 queries. In AGyS, the predicted boxes can differ from the annotated boxes. Of the same queries, 9,719 rank the source first (97.92\%), 175 retrieve it at a lower rank, and 31 have no qualifying candidate.

Relative to the fixed 10\% margin, random margins cause the largest drop in Top-1 for matching alone, from 99.89\% to 99.51\% (38 fewer first-place hits). Gaussian blur and the combined transformations each reduce the count by 10. For AGyS, Gaussian blur causes the largest drop (63 fewer first-place hits), followed by random margins (57 fewer) and the combined transformations (56 fewer). Scaling, sharpening, and changes in background color each change Top-1 by at most 0.13 percentage points in either setting.

\subsection{Efficiency Analysis}
\label{sec:efficiency}

We benchmarked AGyS on a Windows~11 workstation with a 16-core AMD Ryzen~9 9950X3D2 CPU, 48\,GiB of RAM, and an NVIDIA GeForce RTX~5090~D~v2 GPU with 24\,GB of VRAM.

GyDet and GyEnc have 41.35 million and 2.73 million parameters, respectively. With 32-bit floating-point (FP32) inference on the GPU, detection and indexing averaged 38.88\,ms per scan over 743 scans (Table~\ref{tab:efficiency}). With all 197,920 candidate vectors on the GPU, AGyS returned the top five matches in 1.635\,ms per query on average over 100 queries.

\begin{table}[!ht]
\centering\small\setlength{\tabcolsep}{2pt}
\caption{Mean FP32 latency per scan for indexing and per query for search. Detection time excludes preprocessing, coordinate conversion and saving detections.}
\label{tab:efficiency}
\begin{tabular*}{\linewidth}{@{\extracolsep{\fill}}lr@{}}
\toprule
\textbf{Stage} & \textbf{Mean (ms)} \\
\midrule
GyDet forward pass & 18.47 \\
Cropping, encoding and indexing & 20.41 \\
\textbf{Total per scan (timed stages)} & \textbf{38.88} \\
\midrule
Query encoding & 1.132 \\
Scoring all candidates & 0.083 \\
Selecting and returning five results & 0.420 \\
\textbf{Total per query} & \textbf{1.635} \\
\bottomrule
\end{tabular*}
\end{table}

\section{Jiandu Reader}
\label{sec:jiandu-reader}
\begin{figure*}[!t]
\centering
\includegraphics[width=\textwidth]{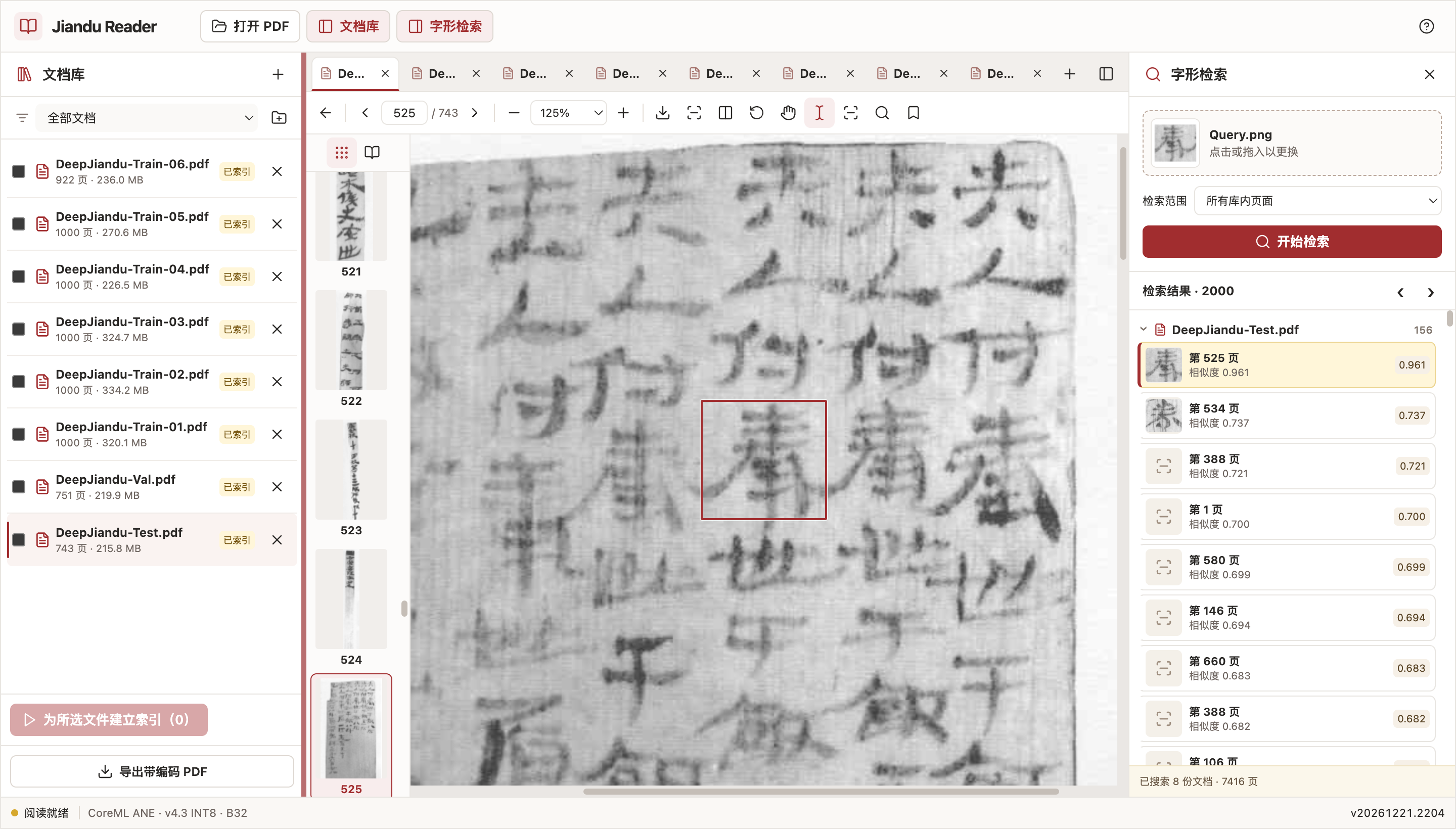}
\caption{The \emph{Jiandu Reader} interface shows the document library on the left, the source scan with the selected glyph outlined in red in the center, and the query and ranked matches on the right (in development).}
\label{fig:jiandu-reader}
\end{figure*}

\emph{Jiandu Reader} is a desktop research tool for Chinese paleography that integrates AGyS into a document reader (Figure~\ref{fig:jiandu-reader}). Scholars can search their local collections by dragging a cropped glyph into the search panel. Opening a match on the original scan lets them use the surrounding text to interpret the character in its sentence.

\emph{Jiandu Reader} runs GyDet and GyEnc locally with 8-bit integer (INT8) weights. Using four CPU threads on the workstation in Section~\ref{sec:efficiency}, ONNX Runtime took a median of 755.66\,ms per scan for detection (four scans) and 0.754\,ms per glyph for encoding (16 crops). In a separate Apple M1 check with 1,192 fixed candidates, the source ranked first with INT8 and FP32 embeddings for 25 and 26 of 27 validation queries, respectively (same scan, $\mathrm{IoU}\geq 0.50$, similarity $>0.50$).

\section{Conclusion}
\label{sec:conclusion}

Given a cropped glyph, AGyS identifies the source scan and locates the exact instance on that scan. GyDet detects candidate glyphs. GyEnc encodes the query and candidate crops, and AGyS ranks the candidates by cosine similarity to the query.

On 89,325 simulated queries from 743 DeepJiandu test scans, keeping low-confidence detections increased coverage from 91.25\% to 99.69\%. With the candidate index fixed, training GyEnc with additional crops from four detectors raised Top-1 from 90.69\% to 98.06\%. AGyS achieved 98.88\% Top-5 and an MRR of 0.9843. For the AGyS code, see \url{https://github.com/H-xie/AGyS}.

We integrated AGyS into \emph{Jiandu Reader} so that scholars can trace a glyph reproduced in an article back to its original context, even when its \emph{liding} is uncertain. They can then examine strokes beyond the crop and read the passage in which the glyph occurs.

In future work, we plan to reduce indexing and search times for large collections and extend AGyS to ancient Chinese manuscripts from other historical periods.

\section*{Acknowledgments}
Haiwen Xie acknowledges financial support from the President's Fund of Minnan Normal University (Grant No.~22517). Lan Lin also gratefully acknowledges the university's support. We thank Yiran Liu and coauthors \citep{liu2025deepjiandu} and their institutions, Northwest Normal University and Southwest University, for making the DeepJiandu dataset freely available. Its release has benefited research in both artificial intelligence and Chinese paleography.

\bibliography{references}
\end{document}